%% file: _main.tex
\documentclass[10pt]{article}
\usepackage[ieee,maxbibnames=3]{amlpreprint}

\usepackage{hyperref}
\usepackage{url}
\usepackage{xurl}

\graphicspath{{figures/}}
\usepackage{tikz}
\usetikzlibrary{arrows.meta,positioning,fit,shapes.geometric,calc}

\title{Towards Training Compact Encoders on Large Language Model Annotated Labels to Check Disclosures in Financial Reports}

\author[1]{Max Hahnbück}
\author[2,3]{Tobias Deu{\ss}er}
\author[1,2]{Cong Zhao}
\author[1,2,3]{Christian Bauckhage}
\author[1,2,3]{Rafet Sifa}
\affil[1]{Fraunhofer IAIS, Sankt Augustin, Germany}
\affil[2]{University of Bonn, Bonn, Germany}
\affil[3]{Lamarr-Institute for Machine Learning and Artificial Intelligence, Bonn, Germany}
\email{max.hahnbueck@iais.fraunhofer.de}


\hypersetup{pdfsubject={cs.CL}}

\begin{document}

\maketitle

\begin{abstract}
When auditors review the notes to a German annual financial statement, they check each statutory disclosure duty of the Commercial Code (HGB) against the text of the report. We describe a pipeline that uses large language models (LLMs) offline, to write the list of duties and to label which report elements satisfy which duty, and then trains a compact sentence encoder that does the matching at inference time without any LLM calls. From the third book of the HGB we derive a 646-item checklist through LLM generation, validation and cross-model review. GPT-4.1 then labels 23,225 elements from 65,221 parsed Bundesanzeiger paragraphs and tables against the 101 notes-related duties, separating complete (strong) from partial (weak) matches. On this data we compare ten multilingual encoders under a common protocol. Untuned encoders do worse than a constant prediction of the five most frequent duties. TSDAE pretraining with a GPT-2 decoder raises every encoder above that baseline, and supervised contrastive training with two or three retrieved hard negatives brings Sensitivity@5 to 0.98--0.99. Synthetic paragraphs generated from the duty combinations seen in real data trail real data by 0.053 on average when weak labels are included, but by only 0.015 when training and evaluation use strong labels alone.
\end{abstract}

\section{Introduction}

Every German corporation that publishes annual financial statements has to explain them in the notes (\emph{Anhang}). Sections 284 to 288 of the German Commercial Code (\emph{Handelsgesetzbuch}, HGB) and a long list of scattered provisions say what the notes must contain: the accounting and valuation methods, the maturity of liabilities, the average number of employees, auditor fees, events after the balance sheet date, and many more. Checking a set of notes against these duties is routine audit work. It is also slow, since the auditor has to read the notes with a checklist next to them and record for each duty where, if anywhere, it is met.

Earlier work on automated list inspection (ALI) framed this as a recommendation problem: for each section of a report, rank the checklist items it is likely to satisfy, so the auditor confirms a short list instead of searching the whole checklist \cite{sifa2019towards,raj2021alibert}. Those systems were trained on expert annotations, and annotations of this kind are expensive. They are also tied to one checklist, so they have to be redone whenever the checklist or the law changes. LLMs can do the matching directly \cite{berger2023towards}, but running a hosted model over every paragraph of every report, against about a hundred duties, costs a lot. Many audit firms also cannot send client documents to an external API at all \cite{deusser2025resource}.

We therefore use LLMs in a different place. They do the expensive, one-off work: turning statute text into a checklist and labelling a large corpus of real report elements. A small encoder then learns from those labels and does the matching at run time, on local hardware, with one forward pass per element. This makes the training data the central question. The labels are produced by a model rather than by auditors. They are skewed, since one duty alone accounts for a fifth of all strong matches. And some of them are partial matches that are hard to call either way.

This paper reports what we learned building such a system for the notes of HGB financial statements. Our contributions are:

\begin{itemize}
\item A data pipeline from statute to labelled evidence: an LLM-built HGB checklist with cross-model review, a parsed corpus of Bundesanzeiger reports, and a retrieve-then-label procedure with GPT-4.1 that separates strong from weak matches (Section~\ref{sec:data}).
\item A comparison of ten encoders under one training and evaluation protocol. It covers TSDAE and SimCSE pretraining, the choice of TSDAE decoder, supervised contrastive training, and random versus retrieved negatives (Section~\ref{sec:exp}).
\item A synthetic data generator conditioned on the duty combinations observed in real reports. Its usefulness depends strongly on whether weak labels are part of the task.
\item A frequency-prior baseline. It shows that untuned general-purpose encoders are not usable for this task. A constant answer beats most of them.
\end{itemize}

\section{Related Work}

\subsection{Automated Auditing of Financial Reports}

Machine learning support for audits of financial statements has been studied for some time, mostly on German and English reports. Sifa et al.\ \cite{sifa2019towards} introduced ALI, which recommends checklist requirements for report sections. ALiBERT \cite{raj2021alibert} replaced the earlier text representations with fine-tuned BERT models. More recent systems use LLMs to verify regulatory compliance \cite{berger2023towards}, to find contradictions inside a report \cite{deusser2023uncovering}, and to answer questions about regulation through retrieval-augmented generation \cite{hillebrand2024advancing}. Our task is the ALI task. What changes is where the supervision comes from: LLMs produce the checklist and the labels, and we study how well a compact encoder learns from them.

\subsection{Sentence Embeddings and Dense Retrieval}

Bi-encoders map queries and documents into one vector space so that relevance becomes a cosine similarity \cite{reimers2019sentencebertsentenceembeddingsusing,karpukhin2020densepassageretrievalopendomain}. They are cheap at inference, but encoders trained on web data transfer unevenly to specialised domains \cite{thakur2021beirheterogenousbenchmarkzeroshot}, and lexical baselines such as BM25 \cite{robertson-1994-okapi} stay competitive where the vocabulary is fixed. Hybrid retrieval combines both, for example with reciprocal rank fusion \cite{cormack2009reciprocal} or score interpolation \cite{wang2021interpolation}. For documents longer than the encoder input we score chunks and take the maximum per element, a coarse version of the late interaction in ColBERT \cite{khattab2020colbert}.

\subsection{Unsupervised Domain Adaptation}

Two unsupervised objectives are common for adapting sentence encoders to a new domain. SimCSE \cite{gao2021simcse} encodes the same sentence twice with different dropout masks and treats the two outputs as a positive pair under an InfoNCE loss \cite{oord2018representation,chen2020simpleframeworkcontrastivelearning}. TSDAE \cite{wang2021tsdae} deletes tokens from a sentence, encodes the damaged version into one vector, and trains a decoder to rebuild the original from that vector alone. In the TSDAE paper, the denoising objective adapted better to new domains than contrastive alternatives. We test whether that holds for German regulatory text and for encoders that come without a decoder.

\subsection{Negatives and LLM-Generated Training Data}

Contrastive retrievers improve when the negatives are hard: candidates that the current model ranks highly but that are wrong \cite{xiong2021ance,qu2021rocketqa,robinson2021hard}. Hard negatives can also be false negatives, which hurts more when labels are incomplete. Separately, LLMs are now widely used to create training data for retrieval, by writing queries for existing passages \cite{bonifacio2022inpars,dai2023promptagator} or whole synthetic query--document pairs \cite{wang2024improving}, and to replace crowd annotation \cite{gilardi2023chatgpt}. In finance, synthetic documents have been used to train document classifiers \cite{deusser2025leveraging}, and LLMs have been adapted to German statutes with generated question--answer pairs \cite{bashir2026domainadaptationsyntheticdatafinetuning}. Our setting has both kinds of LLM data at once: model-labelled real elements and model-written synthetic elements.

\section{Building the Supervision}
\label{sec:data}

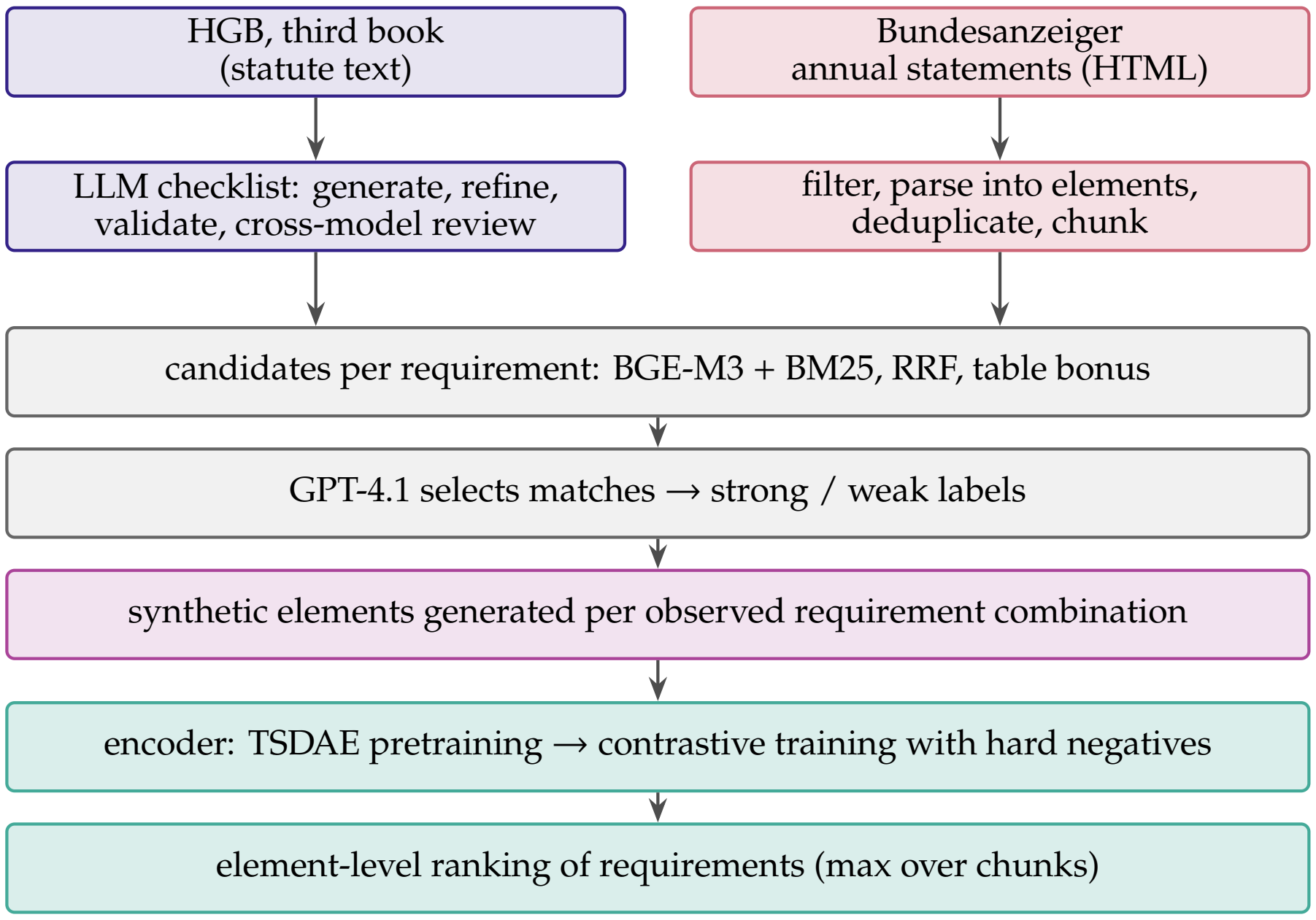
\begin{figure}[t]
\centering
\input{figures/pipeline.tex}
\caption{From statute and published reports to a trained encoder. LLMs are used only in the upper part, offline; at inference time the encoder alone ranks the requirements for each report element.}
\label{fig:pipeline}
\end{figure}

Fig.~\ref{fig:pipeline} gives an overview. The left branch turns statute text into requirements, the right branch turns published reports into elements, and the two meet in the labelling step.

\subsection{Requirements from the HGB}
\label{sec:checklist}

We split the third book of the HGB into 53 blocks of related provisions and let an LLM rewrite each block as short, declarative checklist items. Each item states one auditable duty with an explicit modal verb (\emph{muss}, \emph{hat \ldots\ anzugeben}), names the entities it applies to (for example large corporations or credit institutions), and carries one or more categories from a fixed scheme: balance sheet and income statement, notes, management report, group accounts, special reports, audit, sanctions, and other. Several duties may be bundled into one item only if they cannot be checked separately.

The raw items then go through three LLM passes. An optimisation pass merges duplicates and adds duties the first pass missed. A validation pass checks each item against the statute and rejects items that are definitions rather than duties, or that have the wrong category. A screening pass groups the items by category and flags pairs that might contradict each other. Following \cite{deusser2023uncovering}, every flagged pair goes to a person rather than being resolved automatically.

Two models, GPT-4o \cite{openai2024gpt4o} and DeepSeek-R1 \cite{guo2025}, run this whole pipeline independently. For every block, three further models, Llama-3.3-70B \cite{grattafiori2024llama}, Gemma-3-27B \cite{gemmateam2025gemma3technicalreport} and Mistral Large \cite{mistral_large_2024}, compare the two candidate checklists against the statute and vote for one of them. They do not write items themselves. Using three reviewers from different model families avoids ties and keeps either generator from grading its own output. The final checklist has 646 items, 126 of which concern the notes.

The labelling step in Section~\ref{sec:labels} fed back into the checklist. An item that never matched anything was usually not a disclosure duty at all and was removed. An item that matched hundreds of elements, most of them only partially, usually bundled two duties. The duty to break down the maturity of receivables and liabilities by remaining term is an example: we split it into one item for receivables and one for liabilities. After this refinement the matching uses 101 notes requirements.

\subsection{Report Elements from the Bundesanzeiger}

A crawler collects annual financial statements (\emph{Jahresabschl\"usse}) from the public search of the German Federal Gazette (Bundesanzeiger) and stores the raw HTML of each publication. Filings that exist only as XBRL are skipped. The language attribute of the pages is often wrong, so we infer the language from a random sample of text fragments and drop documents that are not German.

Each document is parsed into \emph{elements}: paragraphs, list items, definition-list entries, tables and headings. Every element keeps a pointer to its nearest preceding heading. Many notes sections in the Bundesanzeiger have no paragraph markup and break lines purely for layout, so paragraphs that contain line breaks are split further. Tables with numeric rows are kept as tables, both as plain text and as Markdown. Tables that only hold running text are treated as paragraphs. Each element is identified by a hash of its normalised text. Small companies often publish nearly the same notes every year, so this hash removes a large amount of exact duplication before anything is embedded or labelled. The result is 65,221 distinct elements.

Elements longer than the encoder input are cut into chunks. Text is split at sentence boundaries and the sentences are packed into chunks under a token budget. Tables are split between rows, and each table chunk gets the table heading prepended, because a row such as ``bis zu einem Jahr: 1.234 TEUR'' means little on its own.

\subsection{Candidate Retrieval and LLM Labelling}
\label{sec:labels}

Asking an LLM about every pair of requirement and element would mean more than six million calls, so we first retrieve candidates. For each requirement we take a pool of $5K$ elements from dense retrieval with BGE-M3 \cite{chen2024bgem3} (exact inner-product search over normalised vectors) and another from BM25, and fuse the two rankings with reciprocal rank fusion \cite{cormack2009reciprocal} ($k=60$). Many notes disclosures are tables, and neither retriever ranks them well, so we z-normalise the fused score inside the pool and add a constant $w_{\text{table}}$ for table elements. A grid search over $w_{\text{table}} \in [0,5]$ on a small silver-labelled set put the best value between 3.5 and 4.5 for every cut-off from top-5 to top-20, and we fix it at 4.0.

GPT-4.1 \cite{openai2025gpt41} then reads the requirement and the ranked candidates in batches of 50 and returns the IDs of the candidates that are explicit evidence for the requirement. Topical similarity alone does not count. Returned IDs are checked against the batch. To limit cost, we always inspect the first 100 candidates and then continue in steps of 50. We stop once the lowest-ranked match found so far lies in the first 70\% of the inspected list, since that means the last 30\% contained no new match. If nothing has matched after the first 100, we stop as well. For the few requirements where this produced too little, a dataset-centred pass showed the model blocks of 20 requirements by 20 elements, without any retrieval ranking.

The selected matches differ in how complete they are. An element that states the remaining terms of all liabilities fully meets the maturity requirement. One that only says ``liabilities are due within one year'' meets it only partly. We therefore label every match as \emph{strong} (complete, self-contained evidence) or \emph{weak} (partial, implicit, or missing context). This step uses requirement-specific prompts with examples of both classes, and we inspected borderline cases by hand. Table~\ref{tab:data} summarises the labels.

\begin{table}[t]
\centering
\caption{Labelled data. ``Strong + weak'' counts every element with at least one match of either kind. $^{\ast}$Predicting the five most frequent training requirements for every test element.}
\label{tab:data}
\footnotesize
\setlength{\tabcolsep}{4pt}
\input{tables/dataset_stats.tex}
\end{table}

The labels are very unevenly distributed. One requirement matches more than 3,000 elements, the median requirement has 18 strong matches, and 12 of the 101 requirements have none. Most elements satisfy exactly one requirement. Of the 13,585 elements with a strong match, 1,477 satisfy two or more requirements, and these fall into 106 distinct combinations. One combination covers 593 elements, while 70 combinations occur fewer than five times each. Counting weak matches as well makes multi-requirement elements almost four times as common (5,431), with 568 combinations.

\subsection{Synthetic Elements}
\label{sec:synthetic}

Real reports cannot always be shared, and the long tail of requirement combinations is thin. We therefore also generate synthetic notes elements with GPT-4.1. The unit of generation is a \emph{pattern}, the sorted set of requirements that one real element satisfies. For each pattern, the prompt contains the texts of its requirements and a few real elements with that pattern as style examples, with an explicit instruction not to copy or paraphrase them. The model then writes several new elements, each of which must satisfy all requirements of the pattern.

Strong and weak labels cannot be mixed safely inside one combination. If a generated paragraph should fully satisfy one duty and only partly satisfy another, it is unclear what the model actually produced. We therefore generate strong data from single requirements and from all observed combinations, with the number of elements per pattern following its frequency in the real data. Weak data comes only from single requirements, where the prompt asks for a paragraph that addresses the duty incompletely or implicitly. Synthetic elements go through the same deduplication and chunking as real ones. The result is 25,368 synthetic elements (Table~\ref{tab:data}).

\section{Encoder and Training}
\label{sec:method}

\subsection{Encoder}

All backbones are wrapped in the same module: a Transformer encoder followed by mean pooling over the token states, which gives one embedding per text. We use mean pooling for every backbone, including those released with CLS or last-token pooling, so that differences between runs come from the training and not from the read-out.

For TSDAE, the module gets a decoder. Most of our backbones are encoder-only, so the decoder is a separate model. The framework first tries to load it as a sequence-to-sequence model (T5) and otherwise falls back to a causal language model with added cross-attention layers (GPT-2). If the hidden sizes differ, a linear layer projects the sentence embedding to the decoder width. The decoder then attends to this one vector as a memory of length one. The decoder is discarded after pretraining.

\subsection{Objectives}

\emph{TSDAE} deletes 60\% of the tokens of a sentence $x$, encodes the result into $\mathbf{z}$, and trains the decoder to reconstruct $x$:
\begin{equation}
\mathcal{L}_{\text{TSDAE}} = -\sum_{t=1}^{T} \log p_\phi(x_t \mid x_{<t}, \mathbf{z}).
\end{equation}
\emph{SimCSE} encodes each sentence twice with independent dropout, which gives embeddings $\mathbf{h}_i$ and $\mathbf{h}'_i$, and contrasts them against the rest of the batch:
\begin{equation}
\mathcal{L}_{\text{SimCSE}} = -\frac{1}{N}\sum_{i=1}^{N}\log\frac{e^{\mathrm{sim}(\mathbf{h}_i,\mathbf{h}'_i)/\tau}}{\sum_{j=1}^{N} e^{\mathrm{sim}(\mathbf{h}_i,\mathbf{h}'_j)/\tau}}.
\end{equation}
Both use unlabelled paragraphs from Bundesanzeiger notes.

\emph{Supervised training} uses pairs $(c_i, r_i)$ of a chunk and a requirement it satisfies. With $\mathbf{u}_i$ and $\mathbf{v}_i$ the embeddings of chunk and requirement, the loss is the same InfoNCE form. The other requirements in the batch act as negatives, together with an optional set $\mathcal{N}_i$ of explicit negatives per pair:
\begin{equation}
\mathcal{L}_{\text{sup}} = -\frac{1}{N}\sum_{i=1}^{N}\log\frac{e^{s_{ii}}}{\sum_{j=1}^{N} e^{s_{ij}} + \sum_{n\in\mathcal{N}_i} e^{s_{in}}},
\label{eq:sup}
\end{equation}
with $s_{ij}=\mathrm{sim}(\mathbf{u}_i,\mathbf{v}_j)/\tau$.
\emph{Random} negatives are requirements drawn uniformly from those the element does not satisfy. \emph{Hard} negatives are the non-matching requirements that the untuned backbone ranks closest to the element. The scale $1/\tau$ is 20 throughout. 'Non-matching' is relative to the gold set of the respective label setting: in the strong-only setting, requirements that carry only a weak match are not excluded and can be drawn as hard negatives.

\subsection{Scoring and Evaluation}

An element $e$ is scored against a requirement $r$ by its best chunk,
\begin{equation}
s(e,r) = \max_{c \in e} \mathrm{sim}\big(f_\theta(c), f_\theta(r)\big),
\end{equation}
and the 101 requirements are ranked by $s(e,r)$ for every test element. This is the ALI view of the task: the auditor looks at an element and gets a short list of duties it may satisfy. Let $G(e)$ be the gold requirements and $\mathrm{Top}_k(e)$ the $k$ highest-ranked ones. Our main metric is
\begin{equation}
\text{Sensitivity@}k = \frac{1}{|E|}\sum_{e\in E}\frac{|\mathrm{Top}_k(e)\cap G(e)|}{\min\big(k,|G(e)|\big)},
\end{equation}
which, unlike plain recall, does not penalise elements that satisfy more than $k$ requirements. We use $k=5$, a list short enough to read at a glance.

Elements are split 70/15/15 into training, validation and test sets with a fixed seed. Validation and test always contain real elements only. Synthetic data, where used, only enters the training set. We evaluate two label settings: \textbf{strong-only}, which considers complete matches, and \textbf{strong + weak}, which also includes partial or implicit matches. Each setting uses its own gold labels and corresponding test split; scores should therefore be compared within, not directly across, settings.

\begin{table}[t]
\centering
\caption{Training configuration shared by all runs.}
\label{tab:config}
\footnotesize
\setlength{\tabcolsep}{4pt}
\input{tables/train_config.tex}
\end{table}

\section{Experiments}
\label{sec:exp}

\subsection{Setup}

We compare ten backbones that differ in size, pretraining and language coverage. They range from general multilingual encoders (mBERT \cite{devlin2019bert}) and a German-only model (GBERT-large \cite{chan2020german}) to current embedding models (mE5 \cite{wang2024multilingual}, mGTE \cite{zhang2024mgte}, BGE-M3 \cite{chen2024bgem3}, Qwen3-Embedding \cite{qwen3embedding}). Some English-centric models are included as well (MPNet \cite{song2020mpnet}, Stella \cite{zhang2024jasper}, ModernBERT \cite{warner2025smarter}). Table~\ref{tab:config} lists the training settings. Unless stated otherwise, experiments use real data with strong and weak labels. Every number is from a single run.

As a reference point, we use a \emph{frequency prior} that predicts the same five requirements for every element: the five most frequent in the training labels. Because the labels are so skewed, this prior is surprisingly strong. It reaches a Sensitivity@5 of 0.449 with strong and weak labels, and 0.589 with strong labels only.\footnote{We computed the prior on a re-created split with the same proportions and seed, since the exact split files are not part of the released code.}

\subsection{Which Decoder for TSDAE?}

TSDAE needs a decoder, and the backbones do not bring one. We tried three: the encoder itself with its language-modelling head (``self''), GPT-2 \cite{radford2019gpt2} with added cross-attention, and T5-small \cite{raffel2020t5}. Table~\ref{tab:decoder} shows the results after TSDAE alone, without supervision. GPT-2 is the best decoder for all five backbones we tested, often by a wide margin. T5, the only model built as an encoder--decoder, helps far less, and for mE5 not at all.

\begin{table}[t]
\centering
\caption{Choice of TSDAE decoder, Sensitivity@5 after unsupervised training only (real data, strong + weak labels).}
\label{tab:decoder}
\footnotesize
\setlength{\tabcolsep}{4pt}
\input{tables/tsdae_decoder.tex}
\end{table}

We think the cause is the single-vector bottleneck. T5 is pretrained to attend over a sequence of encoder states. Here it gets one vector, repeated at every decoding step, so its cross-attention has nothing to select from and the information it learned to use is missing. GPT-2 has never relied on an encoder. To it, the projected embedding is just an extra conditioning signal, and the reconstruction loss pushes the encoder to put as much as possible into that signal. The ``self'' decoder helps some backbones (BGE-M3, mBERT) and does nothing for others (MiniLM, GBERT), which suggests that an MLM head is a weak decoder. We use GPT-2 from here on.

\subsection{Training Recipe}

Table~\ref{tab:paradigm} crosses the unsupervised step (none, SimCSE, TSDAE) with three levels of supervision.

\begin{table}[t]
\centering
\caption{Sensitivity@5 by training recipe (real data, strong + weak labels). Columns give the unsupervised initialisation; column groups add supervised contrastive training without and with hard negatives (two per positive). Best value per backbone and group in bold.}
\label{tab:paradigm}
\footnotesize
\setlength{\tabcolsep}{4.2pt}
\input{tables/training_paradigm.tex}
\end{table}

\textit{Untuned encoders are mostly below the frequency prior.} Without any training, only four backbones beat the constant five-requirement guess, and only mE5 (0.615) by a clear margin. ModernBERT scores 0.184. General-purpose embeddings do not separate the 101 requirements. Many of them use the same vocabulary (\emph{Angabe}, \emph{Anhang}, \emph{Verbindlichkeiten}) and differ in one condition or one object.

\textit{TSDAE helps more than SimCSE.} TSDAE alone raises every backbone, by 0.03 (MPNet) to 0.35 (ModernBERT), and lifts all ten above the prior. SimCSE helps less and leaves mE5 and ModernBERT unchanged. MPNet is the only model for which SimCSE wins. This agrees with the original TSDAE results on domain adaptation \cite{wang2021tsdae}, here for a language and register that none of the backbones was built for.

\textit{Supervision dominates.} One round of contrastive training on the LLM labels takes all backbones to 0.94--0.97, whatever the initialisation (the one exception is GBERT-large after SimCSE, 0.916), and hard negatives mostly add another 0.02--0.04. Once supervision is added, the unsupervised step matters much less. With hard negatives, TSDAE initialisation is best or tied for nine of ten backbones, but the margins are a few thousandths, below what a single run can resolve. The clearer benefit is stability: without pretraining, GBERT-large ends at 0.954 with hard negatives, against 0.989 after TSDAE.

We also tried running both unsupervised objectives one after the other, in either order. Compared with the better single objective, stacking changes Sensitivity@5 by at most 0.036 before supervision (mBERT, SimCSE then TSDAE) and by at most 0.006 after supervision with hard negatives. The order made no consistent difference, so the recipe we recommend uses TSDAE alone.

\subsection{How Many Negatives, and Which?}

\begin{figure}[t]
\centering
\includegraphics[width=\linewidth]{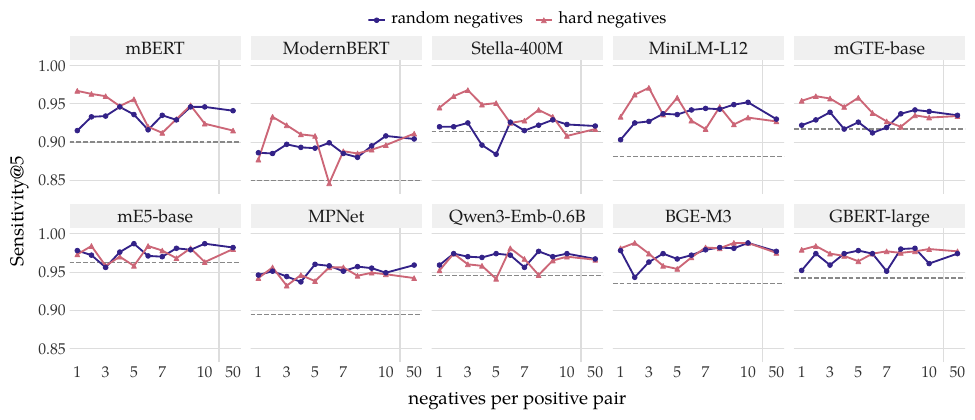}
\caption{Sensitivity@5 against the number of explicit negatives per positive pair (real data, strong + weak labels, no unsupervised pretraining). Dashed: in-batch negatives only. The last position on each axis is 50 negatives.}
\label{fig:negatives}
\end{figure}

Fig.~\ref{fig:negatives} varies the number of explicit negatives per positive pair, from 1 to 50, for random and for hard negatives. This sweep was run separately from Table~\ref{tab:paradigm}, without unsupervised pretraining. The dashed line in each panel is the same model trained without explicit negatives.

Explicit negatives help every model: the best configuration lies 0.03--0.09 above in-batch training alone. They help in different ways, though. Hard negatives reach their best value early, at two negatives for six of the ten models and at one or three for most of the rest. After that, most curves flatten or drop. ModernBERT is the clearest case, falling from 0.933 at two negatives to 0.846 at six. Random negatives behave the opposite way. They improve slowly and for most models peak between eight and ten negatives. At their respective peaks the two kinds are often close. Hard negatives are ahead for seven models, by up to 0.039 (Stella), random negatives for two, by at most 0.004, and BGE-M3 reaches 0.988 either way.

The decline with many hard negatives fits the label situation. The LLM labelled matches for requirement--element pairs that retrieval surfaced, so some requirements that an element really satisfies are missing from its gold set. The more of the nearest requirements we push away as negatives, the more likely we push away one of those. Random negatives rarely hit such a case, but most of them are easy, and they need many more training triplets to carry the same signal. Note that more negatives also mean more triplets per epoch, so the curves mix the effect of the negatives with that of extra optimisation steps. We use two hard negatives as the default. They give the best or near-best result at a small fraction of the cost of ten random ones.

\subsection{Synthetic Data and Label Granularity}

\begin{figure}[t]
\centering
\includegraphics[width=0.7\linewidth]{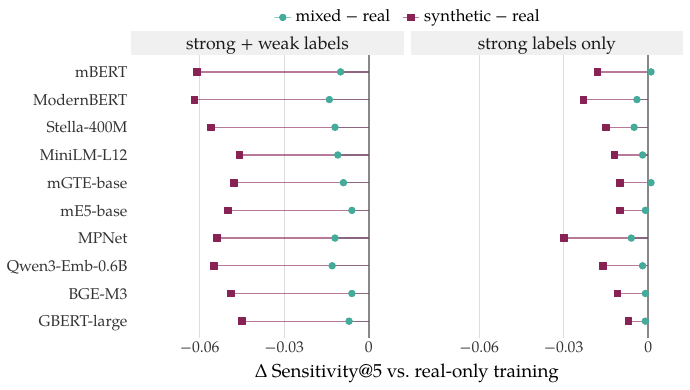}
\caption{Change in Sensitivity@5 relative to training on real data only, after TSDAE and supervised training with two hard negatives. Evaluation is always on real test elements.}
\label{fig:datasource}
\end{figure}

We trained each backbone with the full recipe (TSDAE, then supervised training with two hard negatives) on three training sets: real only, synthetic only, and a mix. The mixed set draws the same number of elements from both sources, and that number is half the size of the smaller source. It therefore contains about half of the real training elements. Fig.~\ref{fig:datasource} shows how far each alternative falls behind real-only training, separately for the two label settings.

With strong and weak labels, synthetic-only training loses 0.053 on average and never less than 0.045. Mixing loses 0.010, which is small given that the mixed set holds half the real data, but it does not help either. With strong labels only, the picture changes. Synthetic data alone gets within 0.015 of real data on average, and within 0.012 for half of the backbones. Mixing costs 0.002 on average and is even marginally ahead for two backbones. The absolute scores in this setting are close to the ceiling (0.995--0.999 for real data), which compresses all differences, but the synthetic gap shrinks much more than the real-data scores rise.

We see two reasons why synthetic data fits the strong setting so much better. The first is structure. The strong synthetic data reproduces the observed requirement combinations at their observed frequencies, while synthetic weak data exists only for single requirements. The real weak labels, in contrast, are what makes multi-requirement elements common (5,431 instead of 1,477, Table~\ref{tab:data}). They also bring overlapping, partial matches that our generator never imitates. The second is what ``weak'' means. A partial match is defined by what is missing, and an LLM asked to write a partial match writes a different kind of incompleteness than real filings show. A synthetic training set can stand in for real data where the target is well defined. It falls short where the target is what real filers happen to leave out.

The strong-only setting is also clearly the easier task. All real-data scores rise from 0.98--0.99 to 0.995--0.999, and even the frequency prior gains 0.14. The two settings have different test sets, so this is not evidence that cleaner labels make better models. It shows that the weak labels are where the difficulty of the task lies.

\subsection{Limitations}
\label{sec:limitations}

All results come from one run per configuration. Most differences after supervised training are in the third decimal, and we do not claim an ordering at that resolution. Splits are drawn at the level of elements, not documents. Hash deduplication removes exact copies, but the same company's notes from different years often differ only in figures. On a re-created split, 12--14\% of test elements match a training element once digits are normalised. This favours every configuration about equally, but it inflates absolute scores, and a document-level or company-level split will give lower numbers.
The labels themselves come from GPT-4.1 with spot checks, not from auditors. Recall is limited by candidate retrieval, and errors in the labels count as errors in the evaluation as well. The unlabelled corpus for TSDAE and SimCSE is drawn from the same source as the test elements. Finally, all experiments cover the notes, one category of a 646-item checklist. The balance sheet, the management report and group accounts remain untested.

\section{Conclusion}

LLMs can produce the supervision for checking disclosures in German annual reports, and a compact encoder trained on that supervision ranks the right HGB duty in its top five for nearly every labelled notes element. Getting there requires some care. Off-the-shelf embeddings lose to a constant guess. TSDAE pretraining with a GPT-2 decoder is the most reliable unsupervised step, and it is the decoder choice that makes it work. Two or three retrieved hard negatives do as much as ten random ones, and more of them start to hurt, probably because the labels are incomplete. Synthetic notes paragraphs, generated per observed duty combination, nearly match real data when the task is restricted to complete matches. They fall clearly short once partial matches are part of the task.

Two steps would make these results more solid: a document-level split with several seeds, and an audit of a label sample by auditors. Beyond that, the encoder is meant to be one component of a larger system. It can retrieve evidence quickly and locally for an LLM that then decides whether a duty is actually fulfilled. Auditor feedback at either stage could then go back into the retriever or the prompts.

\subsubsection*{Acknowledgments}

This research has been partially funded by the Federal Ministry of Education and Research of Germany and the state of North-Rhine Westphalia as part of the Lamarr-Institute for Machine Learning and Artificial Intelligence.

For this paper, Anthropic Claude Opus 5.5 \cite{anthropic2026opus55} was employed to assist in refining and improving the text throughout all sections of this paper. The authors retain full responsibility for the accuracy, integrity, and originality of the work.

\bibliography{main}
\bibliographystyle{amlpreprint}

\end{document}

%% file: figures/pipeline.tex
\begin{tikzpicture}[
  font=\small,
  box/.style={draw, line width=0.8pt, rounded corners=2pt, align=center,
              minimum height=8mm, inner xsep=4pt, inner ysep=2pt},
  req/.style={box, fill=tolindigo!12, draw=tolindigo, minimum width=56mm},
  doc/.style={box, fill=tolrose!20, draw=tolrose, minimum width=56mm},
  lab/.style={box, fill=tolpalegrey!40, draw=black!60, minimum width=118mm},
  enc/.style={box, fill=tolteal!20, draw=tolteal, minimum width=118mm},
  ar/.style={-{Stealth[length=2.2mm]}, line width=0.8pt, draw=black!70},
]
\node[req] (hgb) at (-31mm,0) {HGB, third book\\[-1.5pt] (statute text)};
\node[req] (cl)  at (-31mm,-14mm) {LLM checklist: generate, refine,\\[-1.5pt] validate, cross-model review};
\node[doc] (banz) at (31mm,0) {Bundesanzeiger\\[-1.5pt] annual statements (HTML)};
\node[doc] (parse) at (31mm,-14mm) {filter, parse into elements,\\[-1.5pt] deduplicate, chunk};
\node[lab] (ret) at (0,-29mm) {candidates per requirement: BGE-M3 $+$ BM25, RRF, table bonus};
\node[lab] (llm) at (0,-40mm) {GPT-4.1 selects matches $\rightarrow$ strong / weak labels};
\node[box, fill=tolpurple!15, draw=tolpurple, minimum width=118mm] (syn) at (0,-51mm)
     {synthetic elements generated per observed requirement combination};
\node[enc] (tr) at (0,-63mm) {encoder: TSDAE pretraining $\rightarrow$ contrastive training with hard negatives};
\node[enc] (ev) at (0,-74mm) {element-level ranking of requirements (max over chunks)};
\draw[ar] (hgb) -- (cl);
\draw[ar] (banz) -- (parse);
\draw[ar] (cl.south) -- (cl.south |- ret.north);
\draw[ar] (parse.south) -- (parse.south |- ret.north);
\draw[ar] (ret) -- (llm);
\draw[ar] (llm) -- (syn);
\draw[ar] (syn) -- (tr);
\draw[ar] (tr) -- (ev);
\end{tikzpicture}

%% file: tables/dataset_stats.tex
\begin{tabular}{l r r}
    \toprule
    & strong & strong + weak \\
    \midrule
    \multicolumn{3}{l}{\textit{Real (Bundesanzeiger notes, 65{,}221 parsed elements)}} \\
    Requirements with $\geq$1 match & 89 & 99 \\
    \rowcolor{gray!10}Matched elements & 13{,}585 & 23{,}225 \\
    Requirement--element pairs & 15{,}190 & 29{,}983 \\
    \rowcolor{gray!10}Elements with $\geq$2 requirements & 1{,}477 & 5{,}431 \\
    Distinct requirement combinations & 106 & 568 \\
    \rowcolor{gray!10}Frequency prior, Sensitivity@5$^{\ast}$ & 0.589 & 0.449 \\
    \midrule
    \multicolumn{3}{l}{\textit{Synthetic (GPT-4.1, 25{,}368 generated elements)}} \\
    Requirements covered & 89 & 90 \\
    \rowcolor{gray!10}Requirement--element pairs & 15{,}185 & 27{,}067 \\
    \bottomrule
\end{tabular}

%% file: tables/train_config.tex
\begin{tabular}{l l}
    \toprule
    Component & Setting \\
    \midrule
    Pooling / input length & mean / 128 tokens \\
    \rowcolor{gray!10}Optimiser & AdamW, $2\times10^{-5}$, wd 0.01, warm-up 10\% \\
    Unsupervised corpus & 10{,}000 unlabelled notes paragraphs \\
    \rowcolor{gray!10}SimCSE & 2 epochs, batch 16 (Qwen3: 8) \\
    TSDAE & 4 epochs, batch 16 (Qwen3: 8), 60\% deletion \\
    \rowcolor{gray!10}Supervised & 2 epochs, batch 8, scale $1/\tau=20$ \\
    Hard negatives & top-$k$ by the untuned backbone \\
    \rowcolor{gray!10}Model selection & val.\ Sensitivity@5, every 0.5 epochs \\
    Hardware & NVIDIA V100 32\,GB \\
    \bottomrule
\end{tabular}

%% file: tables/tsdae_decoder.tex
\begin{tabular}{l c c c c}
    \toprule
    Encoder & no TSDAE & self & GPT-2 & T5-small \\
    \midrule
    mBERT & 0.309 & 0.528 & \textbf{0.563} & 0.554 \\
    \rowcolor{gray!10}MiniLM-L12 & 0.481 & 0.481 & \textbf{0.614} & 0.512 \\
    mE5-base & 0.615 & 0.629 & \textbf{0.669} & 0.615 \\
    \rowcolor{gray!10}BGE-M3 & 0.448 & 0.665 & \textbf{0.721} & 0.507 \\
    GBERT-large & 0.365 & 0.365 & \textbf{0.690} & 0.503 \\
    \bottomrule
\end{tabular}

%% file: tables/training_paradigm.tex
\begin{tabular}{l ccc ccc ccc}
    \toprule
    & \multicolumn{3}{c}{unsupervised only} & \multicolumn{3}{c}{+ supervised} & \multicolumn{3}{c}{+ supervised, hard neg.} \\
    \cmidrule(lr){2-4} \cmidrule(lr){5-7} \cmidrule(lr){8-10}
    Encoder & none & SimCSE & TSDAE & none & SimCSE & TSDAE & none & SimCSE & TSDAE \\
    \midrule
    mBERT \cite{devlin2019bert} & 0.309 & 0.384 & \textbf{0.563} & \textbf{0.955} & 0.949 & 0.952 & 0.986 & 0.986 & \textbf{0.987} \\
    \rowcolor{gray!10}ModernBERT \cite{warner2025smarter} & 0.184 & 0.184 & \textbf{0.532} & 0.942 & 0.942 & \textbf{0.949} & 0.982 & 0.982 & \textbf{0.985} \\
    Stella-400M \cite{zhang2024jasper} & 0.374 & 0.489 & \textbf{0.669} & 0.956 & 0.951 & \textbf{0.961} & 0.986 & 0.986 & \textbf{0.988} \\
    \rowcolor{gray!10}MiniLM-L12 \cite{reimers2019sentencebertsentenceembeddingsusing, wang2020minilm} & 0.481 & 0.496 & \textbf{0.614} & 0.952 & \textbf{0.953} & 0.952 & 0.984 & 0.984 & \textbf{0.986} \\
    mGTE-base \cite{zhang2024mgte} & 0.367 & 0.471 & \textbf{0.685} & 0.958 & 0.961 & \textbf{0.965} & 0.988 & 0.988 & \textbf{0.990} \\
    \rowcolor{gray!10}mE5-base \cite{wang2024multilingual} & 0.615 & 0.615 & \textbf{0.669} & 0.959 & 0.959 & \textbf{0.963} & \textbf{0.988} & \textbf{0.988} & \textbf{0.988} \\
    MPNet \cite{song2020mpnet} & 0.497 & \textbf{0.540} & 0.522 & 0.945 & \textbf{0.946} & 0.943 & 0.979 & 0.979 & \textbf{0.980} \\
    \rowcolor{gray!10}Qwen3-Emb-0.6B \cite{qwen3embedding} & 0.496 & 0.559 & \textbf{0.668} & 0.951 & 0.957 & \textbf{0.962} & 0.987 & 0.988 & \textbf{0.989} \\
    BGE-M3 \cite{chen2024bgem3} & 0.448 & 0.505 & \textbf{0.721} & 0.961 & \textbf{0.965} & 0.963 & \textbf{0.990} & 0.988 & 0.989 \\
    \rowcolor{gray!10}GBERT-large \cite{chan2020german} & 0.365 & 0.432 & \textbf{0.690} & 0.942 & 0.916 & \textbf{0.958} & 0.954 & 0.987 & \textbf{0.989} \\
    \midrule
    Frequency prior & \multicolumn{9}{c}{0.449 (top-5 most frequent training requirements, same prediction for every element)} \\
    \bottomrule
\end{tabular}